\documentclass[lettersize,journal]{IEEEtran}
\usepackage{amsmath,amsfonts}
\usepackage{algorithm}
\usepackage{array}
\usepackage[caption=false,font=normalsize,labelfont=sf,textfont=sf]{subfig}
\usepackage{textcomp}
\usepackage{stfloats}
\usepackage{url}
\usepackage{verbatim}
\usepackage{graphicx}
\usepackage{cite}

\usepackage{algorithm}
\usepackage{algpseudocode}
\usepackage{colortbl}
\usepackage{booktabs}
\usepackage{multirow}
\usepackage[table]{xcolor}
\usepackage{booktabs}
\usepackage{graphicx}

\usepackage[normalem]{ulem}
\usepackage{xcolor}

\begin{document}

\title{Beyond Feature Space: Semantic-to-Parameter Generation for Zero-Shot Skeleton-based Action Recognition}

\author{Jianan Li, Shaoxin Wu, Yangtao Zhou, Zhifu Zhao, Hua Chu, Xie Zhongkai, Gairui Bai, Yang Li, Boxun Fu, Fu Li
\thanks{
Jianan Li, Shaoxin Wu, Yangtao Zhou, Hua Chu, and Gairui Bai are with the School of Computer Science and Technology, Xidian University, Xi'an 710071, China.

Zhifu Zhao, Xie Zhongkai, Yang Li, Boxun Fu and Fu Li are with the School of Artificial Intelligence, Xidian University, Xi'an 710071, China.

}
\thanks{Manuscript received July 18, 2024; revised August 16,2021.}}

\markboth{Journal of \LaTeX\ Class Files,~Vol.~14, No.~8, August~2021}%
{Shell \MakeLowercase{\textit{et al.}}: A Sample Article Using IEEEtran.cls for IEEE Journals}


\maketitle

\begin{abstract}
Zero-Shot Skeleton-based Action Recognition (ZSSAR) aims to transfer knowledge from seen to unseen classes by aligning skeleton and text features in a shared embedding space. Existing approaches are trained on data from seen classes and assume unbiased generalization to unseen classes with feature alignment.
However, the shared embedding space is learned under seen-class supervision and is inevitably affected by both seen-class distributions and cross-modal representation discrepancies. As a result, its generalization to unseen classes suffers from two types of bias: (1) inter-domain geometric bias and (2) intra-domain cross-modal bias, both of which hinder effective zero-shot recognition.
To this end, we propose to shift zero-shot transfer from the feature space to the parameter space. Our key insight is that recognition decisions are ultimately shaped by model parameters, and directly synthesizing parameters for unseen classes across inter- and intra-domains helps reduce embedding bias.
Based on this insight, we propose an adaptive Semantic-to-Parameter Generation framework. 
Specifically, to alleviate bias in the inter-domain space, this framework employs a prior-guided parameter-generation module to generate unseen-class parameters using a diffusion model. To further handle the high computational complexity of generating parameters, an AE-based parameter compression strategy is designed. 
Additionally, to reduce intra-domain cross-modal bias, we incorporate a matrix-factorized transfer module based on skeleton-text mapping invariance, facilitating robust knowledge transfer from text to skeleton modalities. Extensive experiments validate the effectiveness of our approach, consistently outperforming existing state-of-the-art methods. 
\end{abstract}

\section{Introduction}

\IEEEPARstart{S}{keleton}-based action recognition plays an important role in video understanding, human--computer interaction, and robotics~\cite{Li_2019_CVPR, Cheng_2020_CVPR,7486569}, because skeletons provide a compact and privacy-friendly representation of human motion. Recent progress has mainly been driven by fully supervised deep learning methods. However, these methods rely heavily on large-scale annotated skeleton datasets, which limits their applicability in real-world scenarios where data collection is costly and action labels are scarce. Zero-shot skeleton-based action recognition (ZSSAR) has emerged as a promising solution, aiming to recognize unseen action categories by transferring semantic knowledge from seen action classes.

\begin{figure}[t]
\centering
\includegraphics[width=\linewidth]{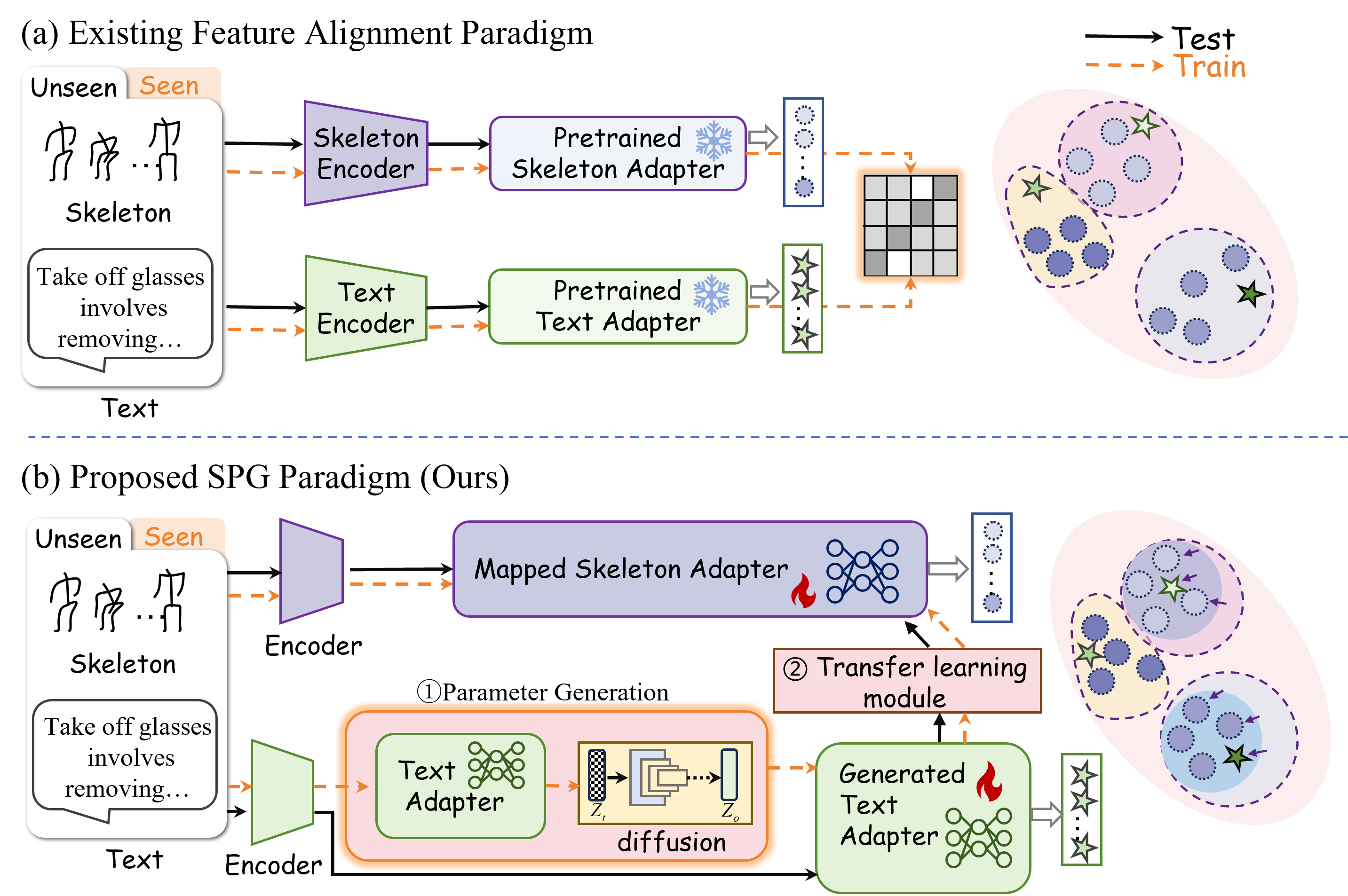}
\caption{Comparison between the existing feature-alignment paradigm and our proposed SPG paradigm.
(a) Existing methods align skeleton and text features in a shared embedding space and recognize unseen classes by similarity matching.
(b) Our SPG framework shifts zero-shot transfer from feature space to parameter space by generating class-specific adapter weights for unseen actions via latent diffusion and cross-modal transfer.}
\label{fig:introduction}
\end{figure}

A common line of ZSSAR methods adopts discriminative metric learning to align skeleton features and text features within a shared embedding space. These methods~\cite{jasani2019skeleton,gupta2021syntactically,zhou2023zero,zhu2024part} transfer knowledge from seen actions to unseen ones, thereby reducing the need to collect and annotate skeleton samples for new categories~\cite{zhou2023zero}. In general, previous ZSSAR methods follow a two-step training process, as illustrated in Fig.~\ref{fig:introduction}(a). First, a skeleton encoder is trained on seen classes with cross-entropy supervision and then frozen to extract skeleton representations. In parallel, a pre-trained text encoder produces class-level semantic embeddings from class names~\cite{jasani2019skeleton,zhou2023zero}, natural-language descriptions~\cite{zhou2023zero,zhu2024part}, or part-of-speech-tagged phrases~\cite{gupta2021syntactically}. Second, an alignment module is learned on seen classes to project skeleton and text embeddings into a shared semantic space. During inference, a given skeleton sequence is classified by comparing its feature with the text embeddings of unseen classes and selecting the most similar one. This feature-alignment pipeline has become a dominant paradigm in ZSSAR due to its encouraging effectiveness.

Despite its empirical success, the feature-alignment paradigm is inherently constrained by the shared embedding space learned under seen-class supervision. Such a space is not unbiased for unseen classes, because its geometry is largely shaped by the distribution of seen classes and its cross-modal alignment is affected by intrinsic representation discrepancies between skeleton and text modalities. As a result, its generalization to unseen classes suffers from two types of bias: \textbf{inter-domain geometric bias} and \textbf{intra-domain cross-modal bias}. First, \textbf{Inter-domain geometric bias} arises because the shared space is optimized using seen-class samples, causing the learned geometry to favor seen-class prototypes or dominant regions. Consequently, unseen actions may be projected toward semantically or visually related seen classes, even when their true decision boundaries should differ. Second, \textbf{Intra-domain cross-modal bias} stems from the intrinsic discrepancy between textual semantics and skeleton dynamics. Textual descriptions usually provide high-level semantic cues, whereas skeleton sequences encode fine-grained spatiotemporal patterns such as body-part coordination, motion direction, and temporal rhythm. This discrepancy may lead to misalignment between skeleton features and unseen text prototypes. Consequently, these biases distort the matching between skeleton features and unseen-class semantics, making the learned feature space insufficient for reliable zero-shot generalization.

To overcome these limitations, we revisit ZSSAR from a parameter-space perspective. The key observation is that recognition decisions are ultimately shaped by model parameters, such as class-specific classifiers or lightweight adaptation weights. Instead of asking whether a skeleton feature is close to a text embedding in a fixed space, we ask how semantic information can instantiate the decision parameters required to recognize an unseen action. By directly synthesizing parameters for unseen classes, the model no longer relies solely on nearest-neighbor matching in a biased embedding space. More importantly, the transfer process becomes explicitly controllable through parameter priors, generation constraints, and cross-modal parameter transformation, rather than implicitly inheriting the biases of feature-level alignment.

Building on this insight, we propose a \textbf{S}emantic-to-\textbf{P}arameter \textbf{G}eneration framework (SPG), as shown in Fig.~\ref{fig:introduction}(b). The core idea is to generate model parameters conditioned on category-level semantic descriptions, enabling zero-shot transfer in the parameter space. Specifically, to alleviate inter-domain geometric bias, we introduce a prior-guided parameter generation module that synthesizes unseen-class parameters under the guidance of seen-class parameter priors. To model the complex distribution of class-specific parameters, we adopt a diffusion-based generator, which performs iterative denoising in the parameter space to produce high-quality weights for unseen categories. To further improve efficiency and scalability, we design an autoencoder-based parameter compression strategy that maps high-dimensional parameters into a compact latent space, allowing the diffusion model to operate on compressed parameter representations instead of full model weights. In addition, to reduce Intra-domain cross-modal bias, we incorporate a matrix-factorized transfer module based on skeleton-text mapping invariance, which facilitates robust knowledge transfer from semantic descriptions to skeleton recognition parameters. To the best of our knowledge, SPG represents a new attempt to formulate ZSSAR as a semantic-to-parameter generation problem rather than a pure feature-alignment problem.

The main contributions of this paper are summarized as follows:
\begin{itemize}
\item We propose a novel Semantic-to-Parameter Generation framework for ZSSAR, shifting the zero-shot transfer mechanism from feature-level alignment to direct parameter synthesis for unseen action classes.
\item We introduce a prior-guided diffusion parameter generator coupled with an autoencoder-based compression strategy, enabling efficient and scalable generation of high-dimensional class-specific parameters.
\item We design a matrix-factorized transfer module based on skeleton-text mapping invariance, which mitigates cross-modal bias and improves the robustness of semantic-to-skeleton parameter transfer.
\item Extensive experiments on multiple ZSSAR benchmarks demonstrate that our approach consistently outperforms state-of-the-art methods, highlighting the effectiveness of the proposed parameter-generation paradigm.
\end{itemize}

\section{Related Work}

\begin{figure*}[t]
    \centering
    \includegraphics[width=\linewidth]{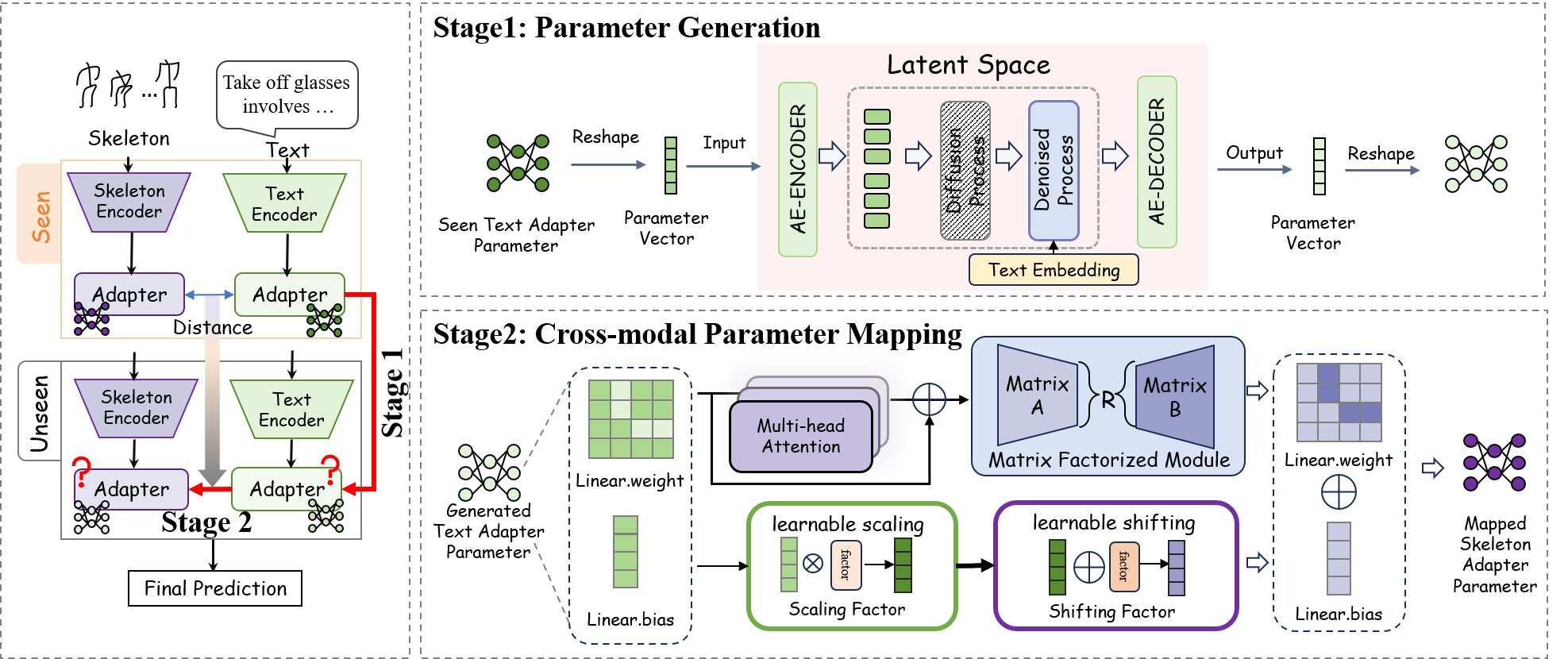}
    \caption{Overview of Semantic-to-Parameter Generation framework. The framework operates in two stages to generate textual and skeletal adapter parameters for unseen classes. (Left) The overall pipeline illustrates the flow from seen-class training to unseen-class inference. (Top Right) Stage 1: Parameter Generation. A AE-based conditional latent diffusion model is used to generate text adapter parameters from semantic embeddings. (Bottom Right) Stage 2: Cross-modal Parameter Mapping. The generated text parameters are decoupled into weights and biases, which are then transformed into skeleton adapter parameters via a matrix-factorized module and learnable scaling and shifting operations, respectively.}
    \label{fig:framework}
\end{figure*}

\subsection{Zero-Shot Skeleton-based Action Recognition}

Zero-shot skeleton-based action recognition (ZSSAR) aims to recognize unseen actions by transferring knowledge from seen classes through semantic descriptions. Existing methods mainly address the visual-semantic gap through global alignment, fine-grained alignment, and representation enrichment.

Global alignment methods map holistic skeleton features and class semantics into a shared embedding space. JPose~\cite{jasani2019skeleton} establishes this correspondence through a common latent space for zero-shot matching. PGFA~\cite{zhou2025zero} and DVTA~\cite{kuang2025zero} further improve global correspondence through prototype-guided and dual-view alignment, respectively. However, holistic action representations may limit the modeling of compositional motion semantics.

Fine-grained methods address this limitation by exploiting local or structural motion-language correspondences. PURLS~\cite{zhu2024part} aligns body-part motion patterns with linguistic components, while STAR~\cite{chen2024fine} and SYNSE~\cite{gupta2021syntactically} exploit semantic attributes or syntactic structures for more detailed alignment. SA-DVAE~\cite{li2024sa} disentangles semantically relevant factors from noisy variations. Complementary approaches enrich representations by synthesizing pseudo-visual features~\cite{xu2025information}, maximizing visual-semantic mutual information~\cite{zhou2023zero}, or incorporating auxiliary RGB information~\cite{liu2025beyond}.

These approaches improve cross-modal correspondence, but their predictions still primarily rely on matching skeleton features with semantic representations in a space learned from seen classes. Our work introduces semantic-conditioned parameter generation into this recognition process. Specifically, the textual semantics of a candidate class set guide the generation of task-specific adapter parameters shared across its classes, allowing the adaptation functions to depend on the semantics of the unseen classification task.

\subsection{Diffusion Models for Generative Tasks}

Diffusion models learn data distributions through a progressive noising process and a corresponding reverse denoising process~\cite{ho2020denoising,song2019generative,song2020denoising}. Latent diffusion further performs this process in a compact representation space, reducing the cost of modeling high-dimensional data~\cite{rombach2022high}. These models have been applied to image generation~\cite{saharia2022photorealistic,nichol2021glide,ramesh2022hierarchical}, audio synthesis~\cite{kong2020diffwave,chen2020wavegrad,liu2023audioldm}, and other conditional generation tasks.

Diffusion models have also been introduced into zero-shot learning to alleviate the absence of visual samples from unseen classes. ZeroDiff~\cite{ye2025zerodiff} synthesizes unseen features through diffusion-based augmentation and guidance, while DIG-ZSL~\cite{fu2024discriminative} generates unseen-class images for classifier training. Diffusion Classifier~\cite{li2023your} follows a different direction by using a pretrained text-to-image diffusion model to estimate image-text compatibility. Although these methods demonstrate the usefulness of diffusion models for zero-shot recognition, they primarily operate in the data, feature, or likelihood space and do not explicitly generate category-adaptive parameters for skeleton action recognition.

More recently, p-diff~\cite{wang2024neural} and RPG~\cite{wang2025recurrent} have shown that diffusion models can also synthesize neural network parameters. Compared with deterministic parameter predictors, diffusion provides a distributional formulation for modeling the potentially complex relationship between task conditions and network parameters. However, existing diffusion-based parameter generators generally target task-level or general network parameter synthesis and do not explicitly condition the generation process on unseen action semantics. They also do not address the transfer from semantic-side parameters to skeleton-side adaptation. Our method connects these two directions by using class-level textual semantics to guide adapter-parameter generation for unseen action categories.

\subsection{Parameter Generation for Zero-Shot Transfer}

Parameter-based transfer learning treats model parameters as carriers of transferable knowledge. Classical approaches transfer knowledge through parameter sharing, matrix factorization, or parameter restriction~\cite{zhuang2011exploiting,zhuang2013triplex,tommasi2009more,tommasi2010safety}. Attribute-based transfer further uses semantic attributes learned from source categories to facilitate the construction of target classifiers~\cite{yu2010attribute}. These studies establish the feasibility of transferring knowledge at the parameter level. However, many of them assume access to target-domain samples, predefined task descriptors, or explicit relationships between source and target models, which limits their direct application to ZSSAR.

Parameter generation provides an alternative by predicting target-specific parameters from auxiliary information. Hypernetworks~\cite{ha2016hypernetworks} generate the weights of a target network using an auxiliary network. More recent methods model parameter generation as a generative process conditioned on task or dataset information~\cite{wang2024neural,wang2025recurrent,jin2024conditional,soro2024diffusion}. These approaches reduce the need for gradient-based adaptation, but they mainly focus on general network weights or task-level parameters. The semantic-to-parameter relationship required for unseen-category recognition, particularly the correspondence between semantic-side and skeleton-side adaptation, remains insufficiently explored.

Since unseen classes provide textual descriptions but no skeleton
samples, text-side parameter generation alone cannot directly support
skeleton recognition. Our framework learns from seen-class tasks to
generate task-specific text-adapter parameters from semantics and map
them to skeleton-adapter parameters, enabling semantic-conditioned
adaptation without using unseen skeleton data.

\section{Problem Formulation}

Zero-shot skeleton-based action recognition (ZSSAR) aims to recognize unseen action classes by transferring knowledge learned from seen classes through textual semantics. A common approach uses skeleton and text encoders to extract motion and semantic features, respectively, and aligns these features in a shared embedding space. Recognition is then performed by matching a test skeleton to the textual descriptions of candidate unseen classes. 

Formally, let $\mathcal{Y}_s$ and $\mathcal{Y}_u$ denote the seen and unseen action label spaces, respectively, with $\mathcal{Y}_s\cap\mathcal{Y}_u=\emptyset$. The training dataset is $\mathcal{D}_s=\{(x^i,t^i,y^i)\}_{i=1}^{N_s}$, where $y^i\in\mathcal{Y}_s$, $t^i$ is the textual description of class $y^i$, and $x^i\in\mathbb{R}^{C\times T\times J\times M}$ is a skeleton sequence containing $C$ coordinate channels, $T$ frames, $J$ joints, and $M$ persons. At test time, given a skeleton $x^j$ and the descriptions of all candidate unseen classes $\{t_y\mid y\in\mathcal{Y}_u\}$, the goal is to predict $\hat{y}^j\in\mathcal{Y}_u$. Evaluation is conducted on $\mathcal{D}_u=\{(x^j,t^j,y^j)\}_{j=1}^{N_u}$, where unseen labels are used only for evaluation, and no skeleton samples from $\mathcal{Y}_u$ are available during training.

Building on this paradigm, our framework exploits the semantic consistency between seen and unseen classes in the text-encoder feature space to generate adapter parameters for unseen classes from their action descriptions. Specifically, two lightweight linear adapters—a skeleton adapter $A_x(\cdot)$ with parameters $\phi_x^s=(w_x^s,b_x^s)$ and a text adapter $A_t(\cdot)$ with parameters $\phi_t^s=(w_t^s,b_t^s)$—project the encoded motion feature and semantic features into a shared embedding space. To generate adapter parameters, we learn two mappings: a semantic-to-parameter mapping from text semantics to text-adapter parameters, and a cross-modal mapping from text-adapter parameters to skeleton-adapter parameters. Together, these mappings enable the generation of both text and skeleton adapters from unseen-class descriptions at test time. As illustrated in Fig.~\ref{fig:framework} (left), the framework comprises two stages, described below.

\textbf{Stage 1: Parameter Generation.}
This stage learns to generate text-adapter parameters from the semantic feature of a classification task. Frozen pretrained skeleton and text encoders first extract features $f_x^s$ and $f_t^s$, which are transformed by the corresponding adapters:
\begin{equation}
\tilde{f}_x^s=A_x(f_x^s;\phi_x^s),
\qquad
\tilde{f}_t^s=A_t(f_t^s;\phi_t^s).
\end{equation}
Here, $\tilde{f}_x^s$ and $\tilde{f}_t^s$ denote the aligned skeleton and text features, while $\phi_x^s$ and $\phi_t^s$ are the adapter parameters shared across the classes within the corresponding task.

To generate text adapters for unseen classes, we learn a mapping $G_1$ using paired observations $(f_t^s,\phi_t^s)$, each comprising the text-encoder features of action descriptions from a seen-class subset and the corresponding text-adapter parameters learned on that subset. The learned generator is then applied to the textual representations $f_t^u$ of the candidate unseen classes:
\begin{equation}
\hat{\phi}_t^s=G_1(f_t^s)
\quad\xrightarrow{\text{Generalize}}\quad
\hat{\phi}_t^u=G_1(f_t^u),
\end{equation}
where $\hat{\phi}_t^s$ and $\hat{\phi}_t^u$ denote generated parameters. The unseen-task parameters $\hat{\phi}_t^u$ are shared across its candidate classes.

\textbf{Stage 2: Cross-modal Parameter Mapping.}
This stage converts the generated text-adapter parameters into skeleton-adapter parameters. Since unseen skeleton samples are unavailable during training, we learn the cross-modal mapping from paired text- and skeleton-adapter parameters obtained from the same seen-class training tasks:
\begin{equation}
\hat{\phi}_x^s=G_2(\phi_t^s).
\end{equation}
The mapping $G_2$ is optimized to reconstruct the corresponding skeleton-adapter parameters $\phi_x^s$. For unseen classes, the mapping learned from seen classes is applied to the text-adapter parameters generated in Stage 1 to obtain the corresponding skeleton-adapter parameters:
\begin{equation}
\hat{\phi}_x^s=G_2(\phi_t^s)
\quad\xrightarrow{\text{Generalize}}\quad
\hat{\phi}_x^u=G_2(\hat{\phi}_t^u).
\end{equation} 
Through the learned mappings $G_1$ and $G_2$, our framework transfers knowledge from seen to unseen classes in parameter space, generating text and skeleton adapters that align test skeleton features with the semantic representations of candidate unseen classes.

\section{Method}

\subsection{Architecture Overview}
We propose a novel \textbf{Semantic-to-Parameter Generation} framework for ZSSAR, which shifts zero-shot transfer from feature-level alignment to parameter-level synthesis. As illustrated in Fig.~\ref{fig:framework}, the framework consists of two main components: a priori-guided text-parameter generation module and a matrix-factorized transfer module.

Specifically, skeleton and text encoders first extract motion and semantic representations, followed by lightweight Linear adapters that adapt both modalities in a shared embedding space. Then, the prior-guided parameter generation module (PGPG) learns a semantic-to-parameter generation function $G_1$ from seen categories, using a conditional diffusion model to generate text-adapter parameters from class-level semantic embeddings. Finally, the matrix-factorized transfer module (MFT) learns a cross-modal parameter mapping $G_2$ from text-adapter parameters to skeleton adapter parameters, allowing unseen categories to obtain category-adaptive skeleton adapters using only their textual descriptions.

By cascading ${G}_1$ and ${G}_2$, our approach constructs an end-to-end pathway: \textit{Semantics $\to$ Text Adapter Parameters $\to$ Skeleton Adapter Parameters}, which enables the direct synthesis of discriminative parameters for both textual and skeletal adapters corresponding to unseen classes based on their linguistic descriptions.

\subsection{Prior-Guided Parameter Generation Module}

As the first stage of our framework, the Prior-Guided Parameter Generation Module (PGPG) learns the semantic-to-parameter mapping $G_1$, which generates text-adapter parameters from class-level textual embeddings. This module enables unseen categories to obtain text-side adaptation using only their textual descriptions.

Directly modeling adapter parameters in the raw space is challenging due to their high dimensionality and complex distributions. To this end, PGPG first uses an AE to project text-adapter parameters into a compact latent space, filtering redundant structures while preserving essential parameter patterns. Then, a conditional latent diffusion model is trained in this compressed space to capture the non-linear correspondence between semantic embeddings and adapter parameter distributions. Guided by textual semantics, the denoising process progressively synthesizes latent adapter parameters, which are decoded to obtain the final text-adapter parameters for unseen categories.

\subsubsection{\textbf{AE-guided Parameter Compression}}
Following the proposed AE-guided parameter compression strategy, we first transform the text-adapter parameters into a structured input for latent encoding. For a text adapter implemented as $Linear(d_t,d_t')$, the parameters learned for a seen-class task are denoted as $\phi_t^s=(w_t^s,b_t^s)$, where $w_t^s \in \mathbb{R}^{d_t' \times d_t}$ is the weight and $b_t^s \in \mathbb{R}^{d_t'}$ is the bias vector. Due to the high dimensionality of these parameters, directly operating in the raw parameter space is computationally inefficient.
We first flatten the weight $w_t^s$ and concatenate it with the bias vector $b_t^s$ to form a unified parameter vector. To organize the adapter parameters into a representation suitable for AE encoding, the vector is divided into fixed-length slices. If the last slice is shorter than the predefined length, zero padding is applied to ensure consistent dimensions. The resulting slices are then stacked into a structured parameter representation and fed into the AE encoder, yielding a compact latent vector ${z}$ that summarizes the original adapter parameters.

Based on this latent vector, the AE decoder reconstructs the structured adapter parameters and produces $\hat{\psi}_t^s$. This reconstruction process encourages ${z}$ to preserve the essential information of the original parameter structure $\psi_t^s$, while providing a compact latent space for subsequent diffusion-based generation.
\begin{equation}
    \label{eq:ae_loss}
    \mathcal{L}_{\text{AE}}=\left\|\psi_t^s - \hat{\psi}_t^s\right\|_2^2
\end{equation}

By minimizing this objective, the AE effectively learns a compact latent manifold that preserves essential parameter structures, ensuring both efficient compression and high-fidelity reconstruction.

\subsubsection{\textbf{Diffusion-based Parameter Generator}}
After obtaining the latent parameter space through AE-guided parameter compression, we perform semantic-conditioned generation within this compact space. Since adapter parameters for unseen classes should be aligned with their category semantics, unconditional generation is insufficient. We therefore condition the diffusion process on textual embeddings $f_t^s$, enabling the model to learn a semantic-to-latent-parameter mapping. 

Specifically, let $z_0 \in \mathbb{R}^{d_z}$ denote the clean latent vector encoded by the AE at timestep $t=0$. The forward diffusion process progressively corrupts ${z}_0$ into Gaussian noise. At an arbitrary timestep $t$, the noisy state ${z}_t$ can be sampled directly via:
\begin{equation}
q({z}_t \mid {z}_{0}) = \mathcal{N}({z}_t; \sqrt{\bar{\alpha}_t} {z}_0, (1 - \bar{\alpha}_t) \mathbf{I}),
\end{equation}
where $\bar{\alpha}_t$ is the cumulative noise schedule.

The reverse diffusion process is modeled by a conditional denoising network $\epsilon_\theta(z_t,t,f_t^s)$, where $\theta$ denotes the trainable parameters of the denoising network and $f_t^s$ is the semantic representation of the corresponding seen-class task. Given the noisy latent vector $z_t$, the diffusion timestep $t$, and the semantic condition $f_t^s$, the network predicts the Gaussian noise added during the forward process.
The optimization objective is formulated as:
\begin{equation}
\label{eq:diffusion_loss}
\mathcal{L}_{\text{diff}} = \mathbb{E}_{\mathbf{z}_0, t, \epsilon} \left[ \| \epsilon - \epsilon_\theta({z}_t, t, f^{s}_{t}) \|_2^2 \right].
\end{equation}

By minimizing this objective, the model captures the intrinsic \textit{semantic-to-parameter correspondence}. Leveraging the shared semantic space, this conditional mechanism effectively generalizes, synthesizing discriminative parameters for unseen categories based on their novel semantic descriptions.

\subsection{Matrix-Factorized Transfer Module}

The Matrix-Factorized Transfer Module (MFT) learns a cross-modal mapping $G_2$ from text-adapter parameters to skeleton-adapter parameters. We construct pairs of text-adapter and skeleton-adapter parameters from seen-class tasks to learn the cross-modal mapping $G_2$ between the two parameter spaces.

For a linear adapter with parameters $\phi=(w,b)$, the weight $w$ and bias vector $b$ serve different roles. We therefore map them separately: the weights are transformed through an attention-enhanced low-rank mapping, while the biases are adjusted through an affine transformation:
\begin{equation}
    \hat{w}_x=G_2^w(w_t),
\qquad
\hat{b}_x=G_2^b(b_t).
\end{equation}
The resulting skeleton-adapter parameters are
$\hat{\phi}_x=(\hat{w}_x,\hat{b}_x)$.

\paragraph{Structure-Aware Weight Mapping}
The adapter weight defines transformations across feature dimensions. Let $d'$ denote the shared output dimension of the text and skeleton adapters. To incorporate dependencies among weight elements into cross-modal parameter transfer, we apply multi-head self-attention~\cite{vaswani2017attention} to refine the text-adapter weights:
\begin{equation}
\label{eq:weight_attention}
\widetilde{w}_t^s
=
w_t^s
+
\lambda\,\mathrm{MHA}(w_t^s,w_t^s,w_t^s),
\end{equation}
where the residual scaling coefficient $\lambda$ controls the contribution of the attention residual. 

The cross-modal projection transforms the input feature dimension from $d_t$ to $d_x$ while preserving the shared output dimension $d'$. To reduce this complexity and encourage the mapping to capture shared cross-modal structure, we introduce matrix factorization inspired by the low-rank parameterization used in LoRA~\cite{hu2022lora}.
Specifically, we parameterize this projection with two learnable factors, $U\in\mathbb{R}^{d_t\times r}$ and $V\in\mathbb{R}^{r\times d_x}$, whose product $(U\times V)\in\mathbb{R}^{d_t\times d_x}$ has rank at most $r$. The skeleton-adapter weight is predicted as
\begin{equation}
\hat{w}_x^s=\widetilde{w}_t^s\times(U\times V).
\end{equation}
where $\widetilde{w}_t^s\in\mathbb{R}^{d'\times d_t}$ and
$\hat{w}_x^s\in\mathbb{R}^{d'\times d_x}$. The rank $r$ controls
the capacity of the cross-modal mapping. The resulting
$\hat{w}_x^s$ estimates the skeleton-adapter weight;
the bias vector is mapped separately, as described next.

\paragraph{Distribution-Adaptive Bias Mapping}
The bias vector controls feature-wise activation offsets. We use a channel-wise affine transformation to adjust the text-adapter bias toward its paired skeleton-adapter target:
\begin{equation}
\hat{b}_x^s
=
\alpha\odot b_t^s+\gamma,
\end{equation}
where $\alpha$ and $\gamma$ are learnable scaling and shifting vectors, respectively, and $\odot$ denotes element-wise multiplication. This provides a lightweight bias mapping that complements the weight transformation.

The module is trained by minimizing the joint reconstruction loss:
\begin{equation}
\label{eq:map_loss}
\mathcal{L}_{\mathrm{map}}
=
\|\hat{w}_x^s-w_x^s\|_2^2
+
\lambda_b\|\hat{b}_x^s-b_x^s\|_2^2,
\end{equation}
where $\lambda_b$ balances the contribution of the bias reconstruction term. This objective supervises $G_2$ to recover skeleton-adapter parameters from their paired text-adapter parameters in seen categories. Once trained, $G_2$ is transferred to unseen categories and applied to the generated text-adapter parameters $\hat{\phi}_t^u$, producing the corresponding skeleton-adapter parameters $\hat{\phi}_x^u=(\hat{w}_x^u,\hat{b}_x^u)$.

\begin{algorithm}[t]
\small
\caption{Training and Inference of SPG}
\label{alg:training}

\begin{algorithmic}[1]

\Require Paired adapter parameters $\phi^{s}_{t}$ and $\phi^{s}_{x}$,
and corresponding task semantics $f_t^s$ from seen-class tasks
\Ensure Trained AE encoder $\mathcal{E}$, decoder $\mathcal{D}$,
diffusion model $\epsilon_\theta$, and cross-modal mapping $G_2$

\State \textbf{Stage 1: Train AE Model (PGPG)}
\While{not converged}
    \State Encode $\phi^{s}_{t}$ into the latent vector:
    $z = \mathcal{E}(\phi^{s}_{t})$
    \State Decode:
    $\hat{\phi}^{s}_{t} = \mathcal{D}(z)$
    \State Update $\mathcal{E}$ and $\mathcal{D}$ by minimizing
    $\mathcal{L}_{\mathrm{AE}}$ in Eq.~\eqref{eq:ae_loss}
\EndWhile

\State \textbf{Stage 2: Train Diffusion-based Parameter Generator (PGPG)}
\While{not converged}
    \State Sample parameters $\phi^{s}_{t}$ and corresponding task
    semantics $f^{s}_{t}$
    \State Obtain the latent vector:
    $z_{0} = \mathcal{E}(\phi^{s}_{t})$
    \State Sample $\tau\sim\operatorname{Uniform}\{1,\ldots,T\}$
    and $\epsilon\sim\mathcal{N}(0,\mathbf{I})$
    \State Add noise:
    $z_{\tau}
    = \sqrt{\bar{\alpha}_{\tau}} z_{0}
    + \sqrt{1-\bar{\alpha}_{\tau}}\,\epsilon$
    \State Predict noise:
    $\hat{\epsilon}
    = \epsilon_{\theta}(z_{\tau}, \tau, f^{s}_{t})$
    \State Update $\epsilon_{\theta}$ by minimizing
    $\mathcal{L}_{\mathrm{diff}}$ in Eq.~\eqref{eq:diffusion_loss}
\EndWhile

\State \textbf{Stage 3: Train Matrix-Factorized Transfer (MFT)}
\While{not converged}
    \State Sample paired text parameters $\phi^{s}_{t}$ and skeleton parameters
    $\phi^{s}_{x}$
    \State Predict skeleton parameters:
    $\hat{\phi}^{s}_{x} = G_2(\phi^{s}_{t})$
    \State Update $G_2$ by minimizing
    $\mathcal{L}_{\mathrm{map}}$ in Eq.~\eqref{eq:map_loss}
\EndWhile

\State \textbf{Stage 4: Inference on Unseen Classes}
\State Input unseen-task semantics $f^{u}_{t}$ and sample
$z_{T} \sim \mathcal{N}(0,\mathbf{I})$
\State Denoise the latent vector:
$z_{0} \gets \operatorname{Sampler}
(z_{T},\epsilon_{\theta},f^{u}_{t})$
\State Decode the text-adapter parameters:
$\hat{\phi}^{u}_{t} = \mathcal{D}(z_{0})$
\State Map to the skeleton-adapter parameters:
$\hat{\phi}^{u}_{x} = G_2(\hat{\phi}^{u}_{t})$
\State \Return $\hat{\phi}^{u}_{x}$ and $\hat{\phi}^{u}_{t}$ to
initialize the adapters for recognition

\end{algorithmic}
\end{algorithm}

\subsection{Training and Inference}
\noindent Algorithm~\ref{alg:training} summarizes the four stages of our training and inference pipeline.

\textbf{Stage 1: Train AE Model (PGPG).}
We train an autoencoder on text-adapter parameters $\phi_t^s$ learned from seen-class tasks by minimizing $\mathcal{L}_{\text{AE}}$. The encoder $\mathcal{E}$ compresses the structured parameter representation into a latent vector $z$, and the decoder $\mathcal{D}$ reconstructs the adapter parameters.

\textbf{Stage 2: Diffusion-based Parameter Generator (PGPG).}
Using the trained AE encoder, we obtain clean latent codes $z_0$ for the text-adapter parameters. We then train $\epsilon_\theta$ to predict the added noise conditioned on task semantics $f_t^s$ by minimizing $\mathcal{L}_{\text{diff}}$. This learns a conditional latent distribution from which adapter parameters can be generated by reverse diffusion.

\textbf{Stage 3: Matrix-Factorized Transfer (MFT).}
We train the cross-modal mapping $G_2$ on paired text- and skeleton-adapter parameters from the same seen-class tasks. Minimizing $\mathcal{L}_{\mathrm{map}}$ enables $G_2$ to predict $\hat{\phi}_x^s=G_2(\phi_t^s)$ and learn the correspondence between the two parameter spaces.

\textbf{Stage 4: Inference on Unseen Classes.}
Given the semantic representation $f_t^u$ of the candidate unseen classes, we sample $z_T\sim\mathcal{N}(0,\mathbf{I})$ and perform conditional reverse diffusion to obtain $z_0$. The decoder produces text-adapter parameters $\hat{\phi}_t^u=\mathcal{D}(z_0)$, which are mapped to skeleton-adapter parameters $\hat{\phi}_x^u=G_2(\hat{\phi}_t^u)$. These generated parameters initialize the two adapters for recognition over the candidate unseen classes.

\section{Experiment}

\subsection{Datasets}
We evaluate our method on three widely used zero-shot action recognition benchmarks: NTU60, NTU120, and PKU-MMD. \textbf{NTU RGB+D 60}~\cite{shahroudy2016ntu} is a skeleton-based action recognition dataset containing 56,880 video samples across 60 action classes performed by 40 subjects. \textbf{NTU RGB+D 120}~\cite{liu2019ntu} extends NTU60 to 114,480 samples covering 120 action classes, performed by 106 subjects across 32 camera setups. \textbf{PKU-MMD}~\cite{liu2017pku} contains over 1,000 sequences from 66 subjects across 51 action classes. Its temporally annotated 3D skeleton data contain 25 joints per frame and pose challenges for modeling long-term temporal dependencies.

\subsection{Adapter-Weight Dataset Construction}

To learn the mappings from textual semantics to text-adapter parameters and from text-adapter parameters to skeleton-adapter parameters, we construct a paired adapter-parameter dataset for each benchmark split exclusively from seen classes. An $a/b$ split contains $a$ seen classes and $b$ unseen classes. Within each split, we sample class subsets exclusively from the seen classes and train a text adapter and a skeleton adapter for each subset. Each dataset entry pairs the aggregated textual representation of a class subset with its learned text- and skeleton-adapter parameters. Detailed sampling and construction procedures are provided in the supplementary material.

\begin{table}[t]
\footnotesize
\centering
\caption{Comparison with state-of-the-art methods under different
seen/unseen class splits. All values are classification accuracies
(\%). The best results among the compared methods are bold with a blue background; second-best results have a light blue background. -- denotes unavailable results.}
\label{tab:sota_comparison}
\setlength{\tabcolsep}{3pt}
\renewcommand{\arraystretch}{1.1}
\begin{tabular*}{\linewidth}{@{\extracolsep{\fill}}lcccccc@{}}
\toprule
\multirow{2}{*}{Method}
& \multicolumn{2}{c}{NTU 60}
& \multicolumn{2}{c}{NTU 120}
& \multicolumn{2}{c}{PKU-MMD} \\
\cmidrule(lr){2-3}
\cmidrule(lr){4-5}
\cmidrule(lr){6-7}
& 55/5 & 48/12
& 110/10 & 96/24
& 46/5 & 39/12 \\
\midrule
PURLS~\cite{zhu2024part}
& 79.23 & 40.99 & 71.95 & 52.01 & -- & -- \\

SMIE~\cite{zhou2023zero}
& 77.98 & 40.18 & 65.74 & 45.30 & 67.15 & -- \\

STAR~\cite{chen2024fine}
& 81.40 & 45.10 & 63.30 & 44.30 & 76.30 & 50.20 \\

SA-DVAE~\cite{li2024sa}
& 82.37 & 41.38 & 68.77 & 46.12 & 66.54 & -- \\

MKTZ~\cite{chen2024mktz}
& 83.94 & 41.61 & 68.87 & 44.60 & 78.62 & -- \\

Neuron~\cite{11094274}
& \cellcolor{blue!10}86.90
& 62.70
& 71.50
& 57.10
& \cellcolor{blue!10}81.93
& \cellcolor{blue!10}55.61 \\

SCoPLe~\cite{11094085}
& 84.10 & 52.96 & 74.53 & 52.17 & 71.41 & -- \\

TDSM~\cite{11444887}
& 86.49 & 56.03 & 74.15 & 65.06 & -- & -- \\

Flora~\cite{chen2026learningneighborawaresemanticsdeciding}
& 86.30
& \cellcolor{blue!10}65.30
& \cellcolor{blue!20}\textbf{79.60}
& \cellcolor{blue!20}\textbf{66.40}
& 71.60
& -- \\

CrossDiffAE~\cite{11594951}
& 84.37
& 62.11
& \cellcolor{blue!10}78.47
& 57.15
& 73.40
& -- \\

\midrule
\textbf{Ours}
& \cellcolor{blue!20}\textbf{87.95}
& \cellcolor{blue!20}\textbf{67.52}
& 74.73
& \cellcolor{blue!10}65.22
& \cellcolor{blue!20}\textbf{83.20}
& \cellcolor{blue!20}\textbf{58.06} \\
\bottomrule
\end{tabular*}
\end{table}

\subsection{Comparison with State-of-the-Art Methods}

To evaluate the overall effectiveness of SPG, we compare it with recent state-of-the-art methods on NTU 60, NTU 120, and PKU-MMD under standard zero-shot evaluation protocols. As shown in Table~\ref{tab:sota_comparison}, SPG achieves the best performance in four of the six settings.
On NTU 60, SPG obtains $87.95\%$ and $67.52\%$ accuracy under the 55/5 and 48/12 splits, outperforming the strongest competing methods by $1.05$ and $2.22$ percentage points, respectively. Similar gains are observed on PKU-MMD, where SPG achieves $83.20\%$ and $58.06\%$ on the 46/5 and 39/12 splits, surpassing the second-best results by $1.27$ and $2.45$ points.
On NTU 120, SPG remains competitive but does not outperform the strongest baselines. This may be partly attributed to the presence of more semantically similar and fine-grained action categories, which place greater demands on inter-class discrimination. In contrast to methods such as Flora, which explicitly exploit neighborhood-aware semantics and fine-grained distributional cues, SPG focuses primarily on learning transferable semantic-to-parameter relationships. This suggests that explicitly modeling inter-class structure in the generated parameter space may further improve discrimination among closely related unseen actions

\subsection{Ablation and Parameter Analysis}

\begin{table}[b]
\small
\centering
\caption{Ablation study evaluating the effectiveness of each module.
All values are classification accuracies (\%).}
\label{tab:ablation}
\begin{tabular}{ccc}
\toprule
Method & NTU 60 55/5 & PKU-MMD 46/5 \\
\hline
PGFA(Baseline) & 80.45 & 78.34 \\
\hline
w/o PGPG & 81.12 & 78.80 \\
w/o MFT & 85.35 & 81.55 \\
\hline
\rowcolor{blue!20}
\textbf{SPG} & \textbf{87.95} & \textbf{83.20 }\\
\bottomrule
\end{tabular}
\end{table}

\subsubsection{Effectiveness of Key Components}

Table~\ref{tab:ablation} evaluates the contributions of PGPG and MFT on NTU-60 and PKU-MMD. The complete SPG model achieves the best performance, surpassing the PGFA baseline by $7.50$ and $4.86$ percentage points, respectively. Removing PGPG causes substantial drops of $6.83$ and $4.40$ points, showing that semantic-conditioned parameter generation is the primary contributor to unseen-class adaptation. Removing MFT also consistently degrades performance by $2.60$ and $1.65$ points, validating the benefit of transferring semantic-side adaptation to the skeleton modality. The full model consistently performs best, indicating that PGPG and MFT provide complementary benefits.

\subsubsection{Comparison with Different Parameter Generators}



To verify the effectiveness of the proposed diffusion-based parameter generator, we compare SPG with two deterministic semantic-to-parameter baselines: an MLP generator and a hypernetwork generator. For a fair comparison, all variants use the same semantic features, generate adapter parameters with the same architecture and dimensionality, and share the same recognition backbone. As shown in Table~\ref{tab:generator_comparison}, the proposed 1D-CNN diffusion generator substantially outperforms both deterministic alternatives, achieving a 9.36 percentage-point gain over the MLP baseline. Notably, the hypernetwork brings no improvement despite its higher capacity, indicating that simply increasing the complexity of a deterministic generator is insufficient. These results demonstrate that diffusion provides a more effective mechanism for semantic-to-parameter generation, better capturing the complex mapping from class semantics to adapter parameters.

\begin{table}[t]
\centering
\caption{Comparison of different semantic-to-parameter generation strategies on NTU60 55/5. $\Delta$ denotes the accuracy difference relative to the MLP baseline in percentage points (pp).}
\label{tab:generator_comparison}
\resizebox{\linewidth}{!}{
\begin{tabular}{lccc}
\toprule
Generator & Params & NTU60 55/5 Acc.(\%) & $\Delta$ (pp) \\
\midrule
MLP generator & 0.09M & 78.59 & 0.00 \\
Hypernetwork & 1.15M & 78.33 & $-0.26$ \\
1D-CNN Diffusion generator & 2.46M & \textbf{87.95} & $\mathbf{+9.36}$ \\
\bottomrule
\end{tabular}
}
\end{table}

\begin{table}[b]
\small
\centering
\caption{Effect on different settings of the hyperparameter \(\lambda\) on Mapping Module.}
\label{tab:lamda}
\begin{tabular}{ccc}
\toprule
\multirow{2}{*}{\(\lambda\)}
& NTU 60 Acc.(\%) & NTU 60 Acc.(\%) \\
& 55/5 & 48/12 \\
\midrule
0  & 84.11 & 63.19 \\
\rowcolor{blue!20}
0.1 & \textbf{87.95} & \textbf{67.52} \\
0.2 & 79.71 & 65.94 \\
0.5 & 79.48 & 65.89 \\
0.8 & 80.05 & 65.83 \\
1 & 80.77 & 65.92 \\
\bottomrule
\end{tabular}
\end{table}
\subsubsection{Effect of Residual Scaling Coefficient \(\lambda\)}

To investigate the effect of the residual scaling coefficient $\lambda$ in the Structure-Aware Weight Mapping module, we conduct an ablation study on NTU 60, as shown in Table~\ref{tab:lamda}. Overall, introducing the attention residual improves performance, while excessively increasing $\lambda$ leads to performance degradation. According to Eq.~\ref{eq:weight_attention},  a moderate value allows the attention module to capture dependencies among parameter elements while retaining the semantic prior encoded in the original adapter parameters. In contrast, an overly large $\lambda$ may cause the residual term to dominate the original parameters, weakening the preserved semantic structure.

\subsubsection{Effect of Diffusion Time Steps}

\begin{figure}[t]
\centering
\includegraphics[width=0.4\textwidth]{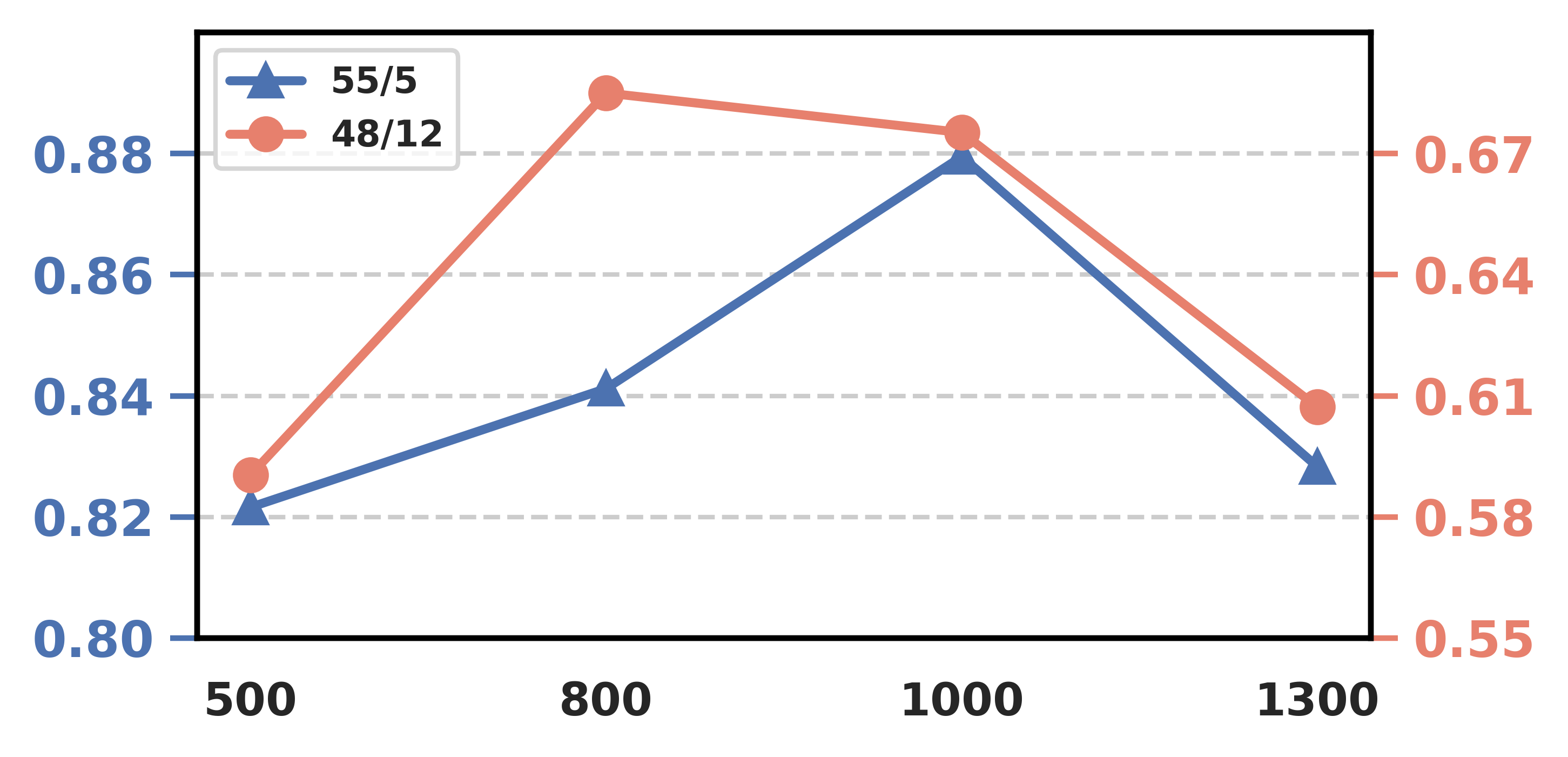}
\caption{Effect of diffusion timesteps on top-1 accuracy under the NTU60 55/5 and 48/12 splits. The blue left y-axis reports accuracy for the 55/5 split, while the orange right y-axis reports accuracy for the 48/12 split.}
\label{fig:timestep}
\end{figure}

Figure~\ref{fig:timestep} investigates the effect of diffusion timesteps on NTU-60 under the 55/5 and 48/12 splits. The results show that performance is sensitive to the diffusion length, with the best accuracy achieved at 1,000 steps for the 55/5 split and 800 steps for the 48/12 split. However, further increasing the number of timesteps leads to a clear performance degradation, particularly beyond 1,000 steps. This suggests that an excessively long diffusion process may complicate parameter-distribution modeling and denoising, thereby reducing the quality of generated unseen-class parameters.

\subsection{Mechanism Analysis}

\begin{figure}[b]
\centering
\tiny
\begin{tabular}{cc}
\includegraphics[width=0.22\textwidth]{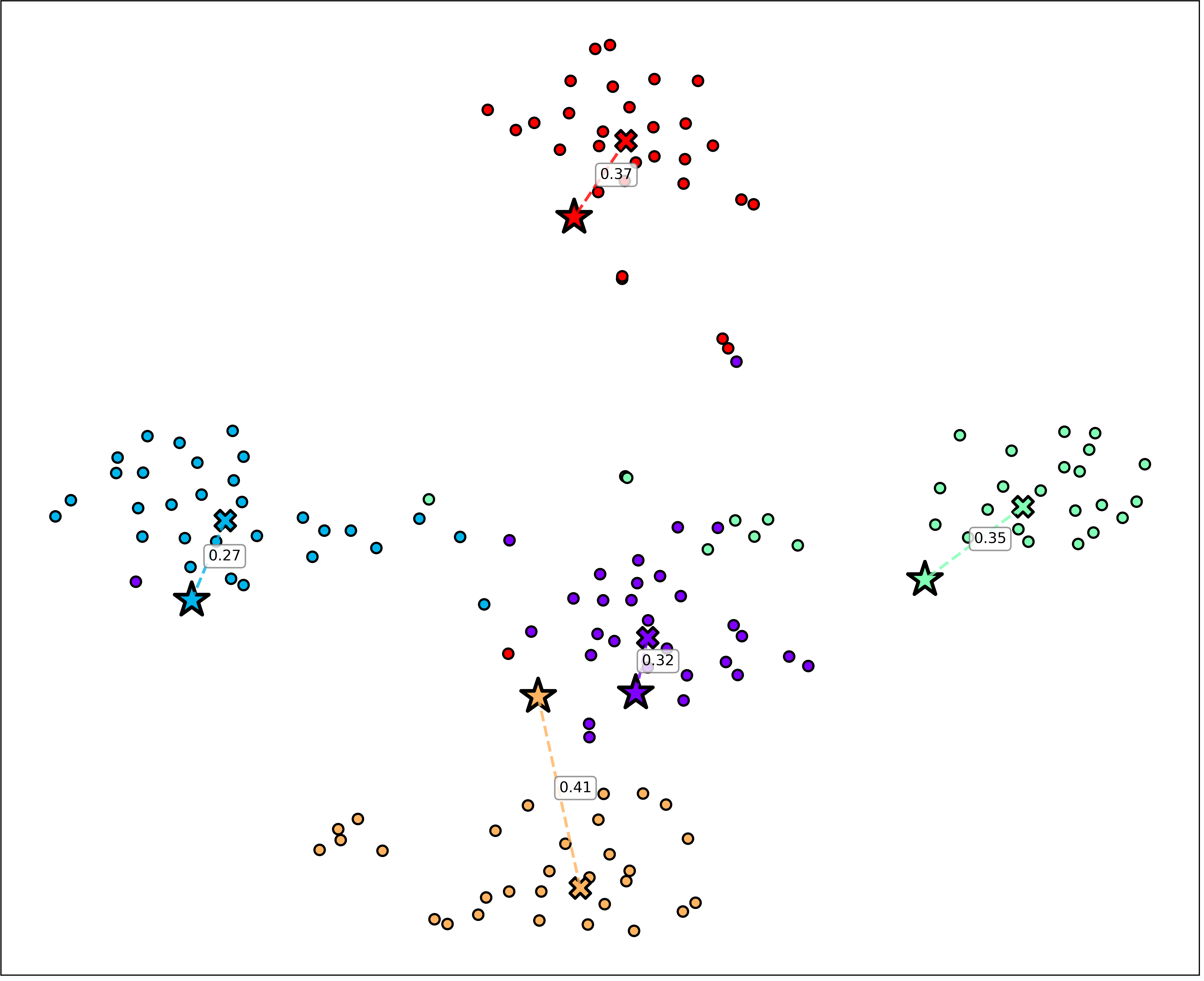}
&
\includegraphics[width=0.22\textwidth]{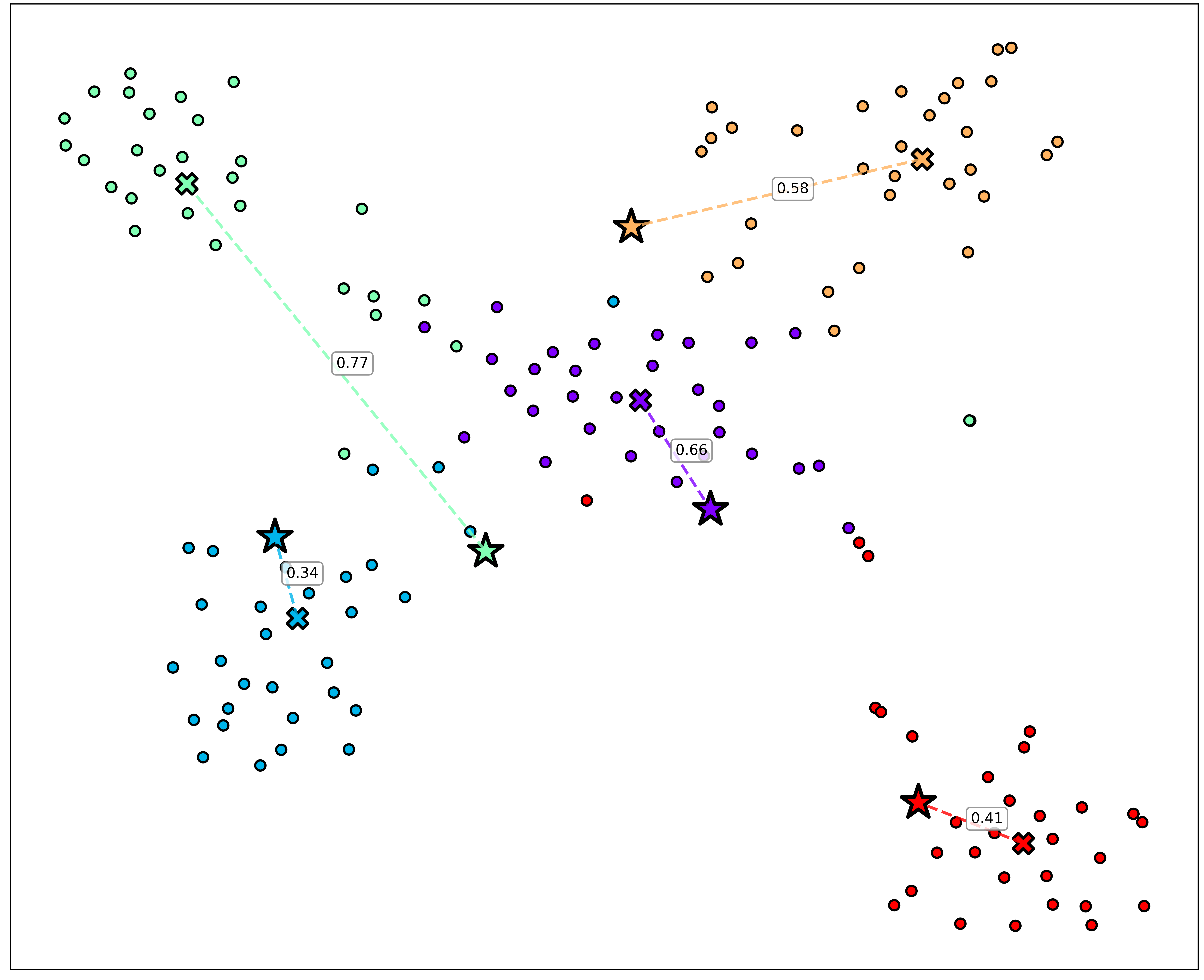}
\\
(a) Our Method & (b) Traditional Method \\
\end{tabular}
\caption{t-SNE visualization of cross-modal alignment on unseen action categories. Compared with the conventional method in (b), SPG in (a) achieves more consistent cross-modal alignment while largely preserving the category-specific structure of skeleton representations.}
\label{fig:tsne}
\end{figure}

\subsubsection{t-SNE Visualization of Unseen Class Representations}

To examine whether SPG generalizes the cross-modal alignment learned from seen categories to unseen categories, we visualize the text--skeleton distributions of unseen classes using t-SNE. As shown in Fig.~\ref{fig:tsne}, colored circles denote skeleton samples, stars denote textual semantic prototypes, and crosses denote skeleton feature centroids. The dashed lines indicate text--skeleton alignment distances for each category. Compared with the conventional method, SPG reduces the average alignment distance from $0.550$ to $0.343$, achieving a relative reduction of $37.6\%$. Meanwhile, the skeleton samples remain compact and separable across categories, indicating that the improved alignment is not caused by feature collapse. These results show that SPG better transfers seen-category cross-modal correspondence to unseen categories, improving text--skeleton consistency while preserving discriminative structure.

\begin{figure}[h]
\centering
\includegraphics[width=0.8\linewidth]{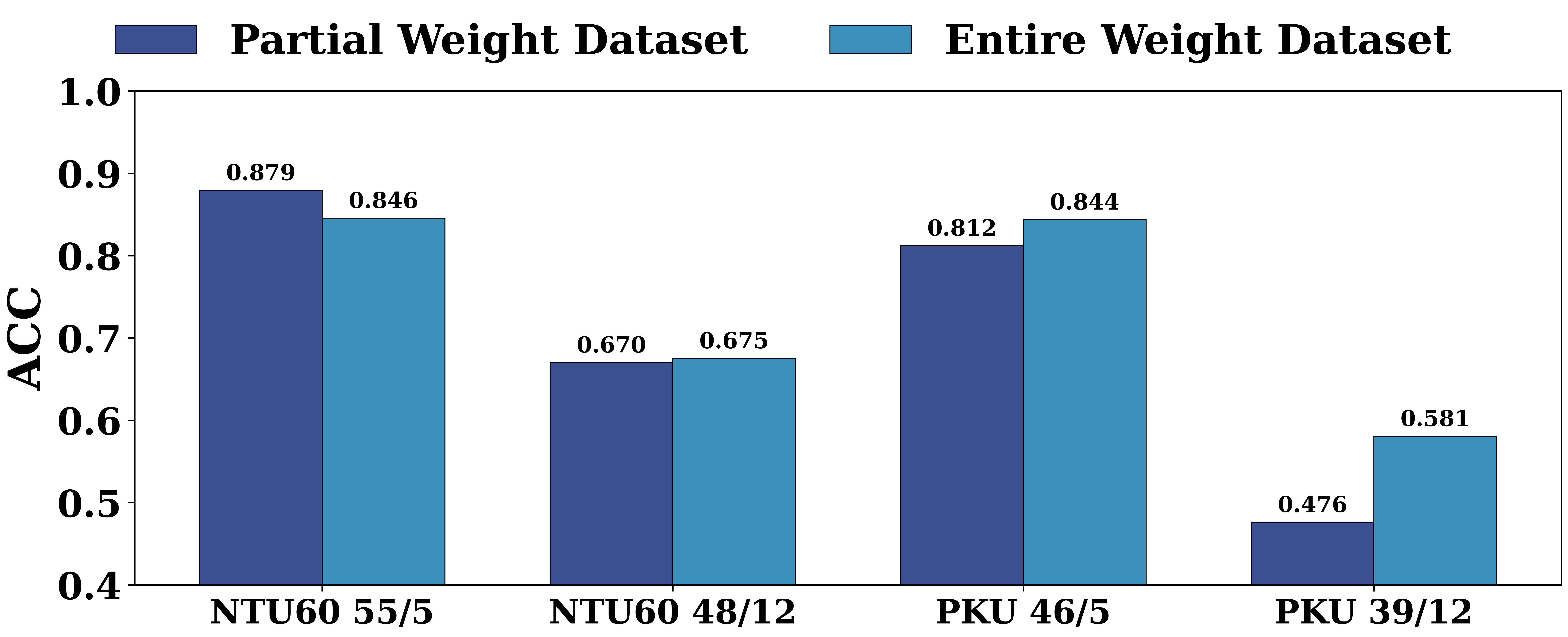}
\caption{Effect of adapter-weight dataset size on recognition. For each benchmark split, Partial uses a subset of its complete adapter-weight dataset, while Complete uses all entries in that dataset. ACC denotes top-1 classification accuracy reported as a proportion.}
\label{fig:data_scale}
\end{figure}

\subsubsection{Data Efficiency and Scalability Analysis}

We investigate whether increasing the amount of adapter-weight data improves generalization to unseen classes in Fig.~\ref{fig:data_scale}. For each benchmark split, \textit{Complete} uses the full adapter-weight dataset constructed from the corresponding seen classes, while \textit{Partial} uses a subset of the same dataset. As shown in Fig.~\ref{fig:data_scale}, using the complete dataset improves performance on NTU60 48/12 and both PKU-MMD splits, with the largest gain observed on PKU-MMD 39/12, from $47.6\%$ to $58.1\%$. However, the same trend does not hold for NTU60 55/5, where accuracy decreases from $87.9\%$ to $84.6\%$. These results suggest that increasing the amount of adapter-weight training data is beneficial within a certain range, while further increasing the data scale does not necessarily yield additional gains.

\subsubsection{Computational Cost Analysis}

\begin{figure}
    \centering
    \includegraphics[width=\linewidth]{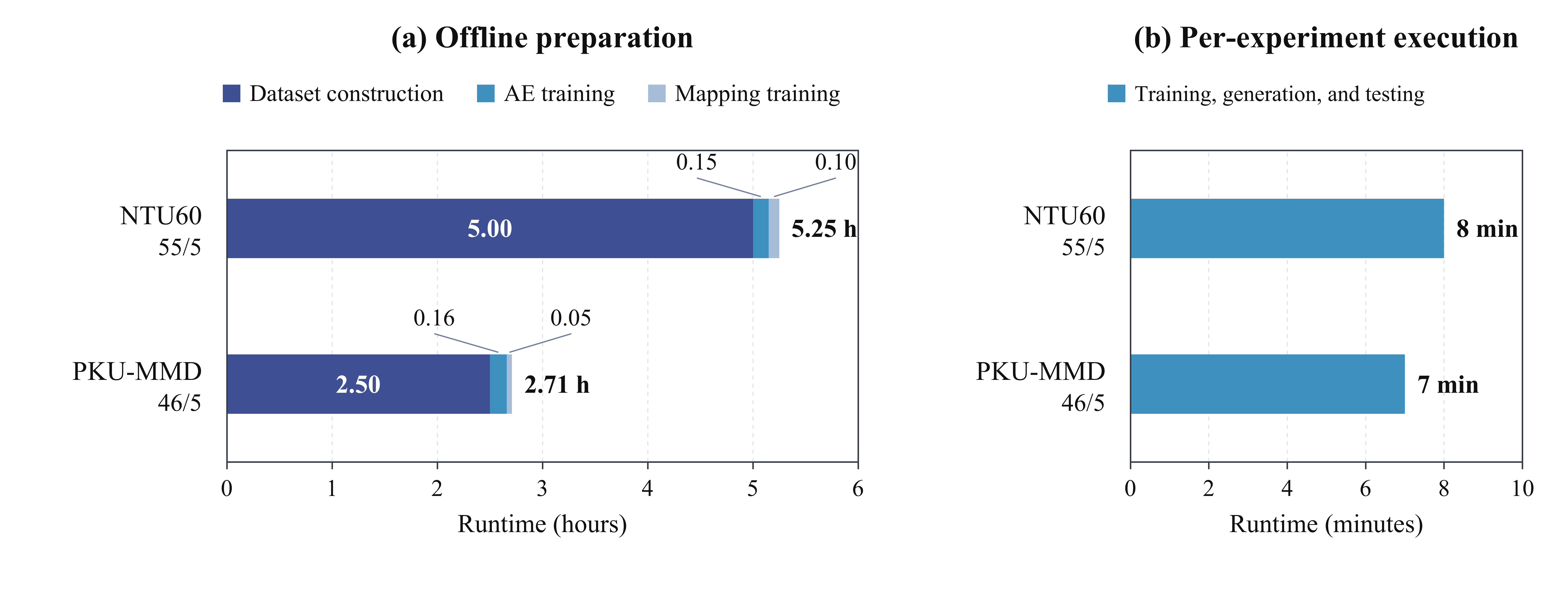}
    \caption{Computational cost of SPG on a single NVIDIA GeForce RTX 3080 12GB GPU. (a) Offline preparation time, including adapter-weight dataset construction, AE training, and cross-modal mapping training. Labels at the bar ends indicate the total offline cost, which is reusable within each fixed split. (b) Per-experiment runtime for diffusion training, adapter generation, and recognition testing. Runtimes are reported in hours and minutes for (a) and (b), respectively.}
    \label{fig:cost}
\end{figure}

To evaluate the computational efficiency of SPG, we report the runtime of different pipeline stages in Fig.~\ref{fig:cost}. All experiments are conducted on a single NVIDIA GeForce RTX 3080 12GB GPU. We divide the computational cost into \textit{reusable offline preparation} and \textit{per-experiment execution}. The offline stage includes adapter-weight dataset construction, AE training, and mapper training, whereas Per-experiment involves diffusion-model training, unseen-class adapter generation, and recognition evaluation.
As shown in Fig.~\ref{fig:cost}, adapter-weight dataset construction accounts for the majority of the offline cost, while AE and mapper training introduce relatively minor overhead. Once the offline preparation is completed, a complete diffusion-training--generation--evaluation run takes only 8 minutes on NTU60 and 7 minutes on PKU-MMD. These results show that the computational overhead of SPG is concentrated mainly in a reusable offline stage, while the cost of subsequent experiments remains modest.

\section{Conclusion}
We propose an adaptive Semantic-to-Parameter Generation framework, pioneering a parameter-space perspective for ZSSAR. Concretely, we employ a Prior-Guided Parameter Generation Module to generate unseen-class parameters using a diffusion model. To further handle the high dimensionality and storage overhead of generated parameters, an AE-based parameter compression strategy is designed. 
Additionally, we incorporate a matrix-factorized transfer module based on skeleton-text mapping invariance, facilitating robust knowledge transfer from seen to unseen domains. Extensive experiments on widely used skeleton action benchmarks demonstrate consistent gains over state-of-the-art ZSSAR methods.

\newpage

\newpage

\bibliographystyle{IEEEtran}
\bibliography{reference}

\vfill

\end{document}